\documentclass[twocolumn]{article}

\usepackage{graphicx}
\usepackage{algorithm}
\usepackage{algorithmic}
\usepackage{subcaption}
\usepackage{appendix}
\usepackage{authblk}
\usepackage{url}
\usepackage{hyperref}
\usepackage{amsfonts}
\usepackage{amsmath}
\usepackage[numbers]{natbib}

\title{TRACE: Explaining Multi-Objective Reinforcement Learning Policies through Trajectory Clustering}

\author[1]{Aimilia Palaska}
\author[1]{Eli Verwimp}
\author[1]{Pieter J. K. Libin}

\affil[1]{Artificial Intelligence Lab, Department of Computer Science, Vrije Universiteit Brussel \footnote{(emily.palaska, eli.verwimp, pieter.libin)@vub.be}}
\date{}

\begin{document}

\maketitle

\begin{abstract}
Multi-Objective Reinforcement Learning (MORL) supports sequential decision-making under competing objectives, but its resulting policies often remain difficult to interpret. Existing explainability approaches typically focus on isolated state-action pairs or rely on black-box methods, offering limited insight into the behavioral strategies that produce different trade-offs on the Pareto front of optimal policies. This limitation is especially problematic in high-stakes domains, where decision makers must understand both a policy’s outcomes and the sequence of decisions that leads to them. To address this challenge, we introduce TRACE (Trajectory Clustering for Explainability), a computationally efficient and context-adaptable method for interpreting policies through trajectory-level behavioral analysis. TRACE clusters trajectories by modeling and comparing their state-conditioned action distributions, grouping trajectories that exhibit similar action choices in the same state region. We use each cluster’s medoid as its representative trajectory to summarize the identified pattern.  We evaluate TRACE on trajectories collected by ground truth algorithms and a state-of-the-art MORL method in the Deep Sea Treasure and MineCart environments. We also introduce MineTrain, a deterministic variant of MineCart that serves as a benchmark for explainability research by providing ground truth for evaluating explanations. We evaluate our method quantitatively using entropy-based metrics and qualitatively through analyses tailored to each environment. Our results show that TRACE effectively summarizes thousands of trajectories that make up the coverage set into a number of compact clusters, with representative trajectories that capture the clusters' characteristic behaviors. These findings highlight how trajectory-based analyses can help decision makers interpret complex trade-offs between conflicting objectives.
\end{abstract}

\section{Introduction}

Real-world decision-making is challenging, as it typically involves multiple and possibly conflicting objectives. Whether mitigating a crisis, allocating resources, or balancing societal trade-offs, policymakers must simultaneously consider competing goals \cite{Roi13}. For example, the decision to impose social contact reductions during an epidemic is influenced by both infection rates and the societal burden of implementing mitigation measures \cite{Lib20, Rey24}.

The complexity of decision making has driven progress in reinforcement learning (RL) as a decision support framework, where agents are trained to identify policies (i.e., strategies) that can support domain experts in complex sequential decision-making problems~\cite{Lib20}. Building on this foundation, multi-objective reinforcement learning (MORL) addresses settings with more than one objective. Here, we focus on MORL methods that seek to uncover the Pareto front, which includes all solutions where no objective can be improved without worsening another. By identifying all policies that represent Pareto-optimal solutions, these methods leave the final choice to human decision makers, who can use their domain knowledge and practical experience to select the policy that best aligns with their preferred trade-off of objectives.

A critical gap remains between MORL methods and their explainability in decision-making. State-of-the-art MORL algorithms predominantly rely on black-box models, such as neural networks \cite{Rop25, Rey22}. Their lack of explainability makes it difficult for decision makers to understand the resulting policies and can hinder trust in them, particularly in high-stakes domains. Current methods for explaining what MORL models learn typically clarify decisions at the level of isolated state-action pairs. While these decisions may be useful for a particular state, they fail to explain the behavior (i.e., which actions are taken in which state) through which a policy attains a given trade-off and how it relates to alternative policies with similar behaviors. Manual inspection does not scale: the number of ways to reach a solution on the Pareto front can grow exponentially with the number of objectives and the problem size, obscuring meaningful patterns and making trade-offs difficult to interpret.

To address this challenge, we introduce \emph{TRACE} (Trajectory Clustering for Explainability).\footnote{A preliminary version of this paper was accepted to the Multi-Objective Decision Making Workshop at IJCAI-ECAI 2026.} In RL, a trajectory is the sequence of visited states and executed actions (i.e., state-action pairs) selected by a policy over a single episode. TRACE creates white-box representations of trajectories from optimal policies and uses these representations to cluster trajectories based on behavioral similarity rather than outcome alone.

We analyze the resulting clusters and generate intuitive visualizations and explanations, including trajectory grids, sequential graphs and concise trees. By shifting the focus to trajectories, TRACE provides decision makers with structured explanations of policy behavior. These explanations support decision makers in exploring trade-offs between objectives and comparing the behavioral characteristics of alternative policies in light of their preferences.

We evaluate TRACE on two MORL benchmark environments, namely Deep Sea Treasure ~\cite{Vam11} and MineCart~\cite{Abe19}. We further introduce MineTrain, an explainability-oriented benchmark derived from the MineCart environment, whose targeted modifications enable the computation of ground-truth Pareto optimal trajectories, while retaining key aspects of the environment's dynamics. The resulting ground-truth trajectory set, together with an analogous set constructed for Deep Sea Treasure, provides a benchmark for evaluating MORL explainability methods. In both environments, we evaluate TRACE on the ground-truth optimal trajectories and on trajectories generated by policies trained with the state-of-the-art IPRO algorithm~\cite{Rop25}. We quantitatively evaluate TRACE's ability to capture distinct behavioral patterns using medoid distances and entropy-based measures of decisiveness. To support reproducibility and further research, we release our implementation as GPL-licensed python code.\footnote{\url{https://github.com/ANTICIPATE-FWO/trace}}

\section{Background}

\subsection{Multi-Objective Markov Decision Processes}

Sutton and Barto~\cite{Sut18} introduce Markov Decision Processes (MDPs) as a mathematical framework for modeling sequential decision-making problems under uncertainty. An MDP consists of a state space, an action space, transition dynamics, a reward function, and a discount factor. This framework can be extended to settings with multiple  objectives by replacing the scalar reward function with a vector-valued reward function, resulting in a Multi-Objective Markov Decision Process (MOMDP)~\cite{Roi13}. A MOMDP is defined by the tuple:
\begin{equation}
\mathcal{M} = (\mathcal{S}, \mathcal{A}, T, R, \gamma),
\end{equation}
where $\mathcal{S}$ denotes the state space, $\mathcal{A}$ the action space, $T(\mathbf{s}' \mid \mathbf{s}, a)$ the transition probability function describing the dynamics of the environment, $R(\mathbf{s},a)\in\mathbb{R}^d$ the vector-valued reward function representing $d>1$ objectives, and $\gamma \in (0,1]$ the discount factor.

At each discrete time step $t$, the agent observes a state $\mathbf{s} \in \mathcal{S}$, selects an action $a \in \mathcal{A}$ according to the agent's policy $\pi(a|s)$, and receives a vectorial reward $\mathbf{r} = R(\mathbf{s},a)\in\mathbb{R}^d$, after which the system transitions to a new state $\mathbf{s}'$ according to the transition dynamics $T$. Performing multiple steps and collecting the sequences of states, actions and respective rewards constitutes a trajectory $\tau$:
\begin{equation}
    \tau = \{(s_0, a_0, r_0) \dots (s_H, a_H, r_H)\}
\end{equation}
where $H$ denotes the finite horizon. For a given trajectory $\tau$ with a reward sequence $\{\mathbf{r}_t\}_{t=0}^H$ its corresponding discounted return is:
\begin{equation}
    \mathbf{G}(\tau) = \sum_{t=0}^{H} \gamma^{t} \mathbf{r}_t \in \mathbb{R}^d .
    \label{eq:return}
\end{equation}
The expected return of a policy $\pi$,
\begin{equation}
    \mathbf{v}^{\pi} = \mathbb{E}_{\tau \sim \pi}\left[ \mathbf{G}(\tau) \right],
    \label{eq:value}
\end{equation}
is called its value vector. In deterministic environments, a deterministic policy generates a single trajectory $\tau$, so that $\mathbf{v}^{\pi} = \mathbf{G}(\tau)$. This vector represents the cumulative discounted performance of the trajectory across all objectives simultaneously.

\subsection{Pareto Optimality}

Compared to approaches that reduce multiple objectives to a single scalar objective~\cite{Vam11}, Pareto-based approaches preserve the trade-offs between objectives explicitly. The \emph{Pareto front} of rewards consists of policies for which no objective can be improved without worsening at least one other objective. Intuitively, each point on the Pareto front represents a different trade-off between the objectives. This allows decision makers to compare alternative trade-offs and apply their preferences after the set of relevant solutions has been identified, without requiring the objectives to be combined into a single scalar value in advance.

Formally, a value vector $\mathbf{v} \in \mathbb{R}^d$ is said to strictly dominate another vector $\mathbf{u} \in \mathbb{R}^d$ if
\begin{equation}
\left\{
\begin{aligned}
v_i &\succeq u_i && \forall i \in \{1,\dots,d\}, \\
v_j &\succ u_j   && \text{for at least one } j.
\end{aligned}
\right.
\end{equation}
A value vector is Pareto-optimal if it is not strictly dominated by any other feasible vector. The set of all such non-dominated vectors forms the Pareto front.

Finally, it is important to distinguish between non-dominated value vectors and Pareto-optimal policies. A value vector describes a performance outcome in the objective space, whereas Pareto-optimal policies refer to the policies that attain these outcomes. Multiple distinct policies may attain the same value vector and are therefore equivalent from the perspective of the objective values. Consequently, the set of Pareto-optimal policies can contain more policies than there are distinct points on the Pareto front \cite{Hay22}.

\section{Related Work}

Explainable RL aims to improve transparency by clarifying how an agent selects actions and supporting human understanding of learned policies~\cite{Mil24}. In single-objective settings, trajectory-aware explainability methods have been introduced by Deshmukh \emph{et al.} (2023)~\cite{Des23}. Additionally, Metz \emph{et al.} (2023) propose grouping together states using embedding spaces to help understand the agents' behavior and propose visualization methods for state-action pairs to support explainability~\cite{Met23}. Luss \emph{et al.} (2023) identify important states by exploiting locality relationships and demonstrate that state-based explanations are more informative to users than action-level aggregations~\cite{Lus23}. Li \emph{et al.} (2025) propose a model-agnostic framework based on Shapley values, quantifying how individual state features contribute to an agent’s selected action~\cite{Li25}. By clustering the resulting high-dimensional Shapley vectors, they identify distinct regions in the state space associated with different decision strategies and derive inter-cluster decision boundaries. 

Despite growing interest in explainability, research on explainable multi-objective reinforcement learning (XMORL) remains limited~\cite{Ros25}. Chulev and Baier (2026) explain the underlying relationships between objectives by identifying minimal changes in objective preferences that lead to a shift in policy behavior, using Pareto-Conditioned Networks~\cite{Rey22} and a counterfactual approach~\cite{Chu26}.

Complementarily, Osika \emph{et al.} (2024) build on the Pareto-Set Analysis, a multi-objective evolutionary algorithm originally introduced by Ulrich (2013), to investigate the relationship between policy behavior and the objective space~\cite{Osi24, Ulr13}. They represent policy behavior using Frobenius-based metrics over a small set of states selected as most important by the HIGHLIGHTS algorithm~\cite{Ami18}. They then cluster solutions in both the behavioral and objective spaces to reveal connections between these behavioral characteristics and their corresponding objective values. In contrast, our approach represents behavior using the full set of observed state-action pairs, modeling the action choices at each state as probability distributions. We compare these distributions using distance metrics designed to capture differences in state-conditional action behavior, and cluster trajectories directly in this behavioral space to identify and characterize distinct behavioral patterns.

Finally, Rajapakse \emph{et al.} (2026) introduce TREX, a framework for attributing objective trade-offs to behavioral segments of an expert policy~\cite{Raj26}. They encode sub-trajectories using an attention-based transformer~\cite{Zhu23}, cluster the resulting latent embeddings with k-means, and estimate cluster influence by training complementary policies with each cluster excluded from the training data. TRACE addresses a different explanatory task: identifying and summarizing behavioral patterns across complete trajectories generated by policies in Pareto or coverage sets. It defines behavioral similarity through white-box, state-conditioned empirical action distributions, allowing clusters to be characterized directly in terms of observed action choices. These distributions and representative medoid trajectories support behavioral comparison without requiring a learned trajectory encoder or additional policy training.

Despite these advances, existing work has not, to the best of our knowledge, explored clustering in MORL using white-box trajectory representations that explicitly capture behavioral aspects through state-conditioned action distributions, particularly for interpreting different trade-off options among Pareto-optimal trajectories.

\begin{figure}[htbp]
\centering
\includegraphics[width=\linewidth]{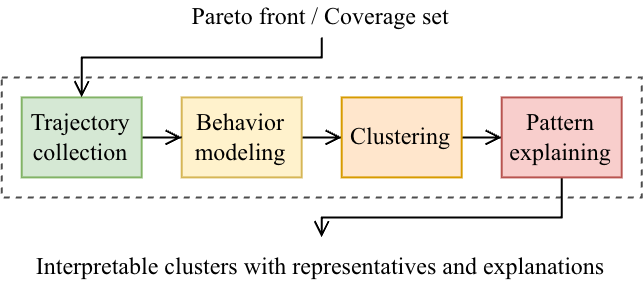}
\caption{\label{fig:pipeline}TRACE's key parts in a high-level pipeline overview.}
\end{figure}

\section{TRACE}

A Pareto-optimal trajectory is defined both in terms of its expected return and its behavior, namely how an agent acted in different states. The goal of TRACE is to summarize the high-dimensional behavior space of all these trajectories into patterns that tie closely to human-level interpretation. TRACE proceeds in four stages, visualized in Figure~\ref{fig:pipeline}. We start by collecting the trajectories that will be analyzed. Then, we model the agent's behavior by reshaping the trajectories into similarity features to enable comparison between the trajectories. We cluster the trajectories with k-medoids, based on their pairwise behavioral distance, so that trajectories that select similar actions in the same states end up in the same cluster. Finally, we propose methods for explaining each cluster by extracting their shared behavioral patterns in a human-interpretable manner.

\subsection{Trajectory collection}

TRACE collects a set of trajectories which forms the basis for all subsequent analysis. Each trajectory is a complete episode of interaction between the agent and the environment, consisting of a sequence of visited states, selected actions, and received rewards. We assume that the provided trajectories correspond to solutions on the Pareto front or to approximations of it, referred to as coverage sets. Importantly, our analysis does not impose assumptions on how these trajectories were obtained. They may be sampled from a trained MORL policy, generated by a ground-truth algorithm, or synthesized as data points. As long as the trajectories are collected in a structured format, TRACE can analyze them to identify representative clusters and provide explanations of the resulting alternatives.

\subsection{Behavior Modeling}

It is not straightforward to assess when two trajectories behave similarly. Trajectories can vary in length, contain large amounts of information from high-dimensional or continuous state spaces, and achieve similar returns through different sequences of states and actions. Thus, behavioral similarity cannot be determined from their returns alone and requires summarizing the state-action sequences of each trajectory into a compact representation that can be compared across the trajectory set.

To incorporate state-dependent structure into the behavioral representation, we condition actions on the states in which they are performed. For a given trajectory $\tau$, we define a state-conditional empirical action distribution,
\begin{align}
    P_\tau(A \mid \mathbf{s}) &= \{p_{k, \tau}(a_k \mid \mathbf{s}) \mid \forall a_k  \in \mathcal{A} \} \\
    p_{k, \tau}(a_k\mid\mathbf{s}) &= 
        \begin{cases}
            \frac{N_{\tau}(\mathbf{s}, a_k)}{\sum_{a' \in \mathcal{A}} N_{\tau}(\mathbf{s}, a') } &, \mathbf{s}\in \tau \\ 
            \frac{1}{\mid \mathcal{A} \mid} &, \mathbf{s} \notin \tau 
        \end{cases} \label{eq:diss}
\end{align}

where $N_{\tau}(\mathbf{s}, a)$ denotes the number of times action $a \in \mathcal{A}$ was taken in state $\mathbf{s}$ along trajectory $\tau$. For visited states, this distribution captures the empirical action-selection behavior of the trajectory and can therefore be viewed as a trajectory-specific approximation of a behavioral policy~\cite{Sut18}.

State-aware empirical action distributions require a discrete state space, which is not always the case. In a continuous state space, the same approach would typically result in very few observations per state, potentially with each state occurring only once. Consequently, trajectories may contain few or no states in common, making their behavioral distributions difficult to compare. To overcome this limitation, we discretize the state space by partitioning each state dimension into a predefined number of bins. Rather than using fixed-width intervals, we employ \emph{equal-frequency discretization}~\cite{Cat91, Ker92, Dou95}, which partitions the observed values according to their rank such that each bin contains approximately the same number of observations. For each resulting bin, we use the empirical mean of the observations assigned to that bin as its representative value. Hereafter, we use the term \emph{state} to refer to both discrete states and the discretized states obtained through this procedure.

Equal-frequency discretization is compatible with continuous action spaces as well. However, the environments considered in this work have discrete action spaces, and we therefore represent the resulting state-conditional action distributions over a finite set of discrete actions.

\subsection{Clustering} \label{subsc:clustering}

We cluster a set of trajectories $\mathcal{T}$ into $k$ clusters using k-medoids~\cite{Kau90}, which, unlike k-means, selects an actual trajectory as the center of each cluster, referred to as the medoid of the cluster. K-medoids can better accommodate arbitrary and custom-defined dissimilarity metrics, including non-Euclidean measures and metrics that are not necessarily consistent with mean-based representations~\cite{Kau90}. This property is particularly well-suited for trajectory clustering, where behavioral similarity may not be adequately captured by simple geometric averages.

To compare trajectories based on their behavioral representations, we employ the Kullback-Leibler (KL) divergence~\cite{Kul51}, which provides a natural measure of dissimilarity between probability distributions. Unlike measures that compare probability values independently, KL divergence captures differences in how probability mass is distributed across actions. For two action distributions (Q) and (R), it is defined as:
\begin{equation}
d_{KL}(Q \parallel R)
=
\sum_{a \in \mathcal{A}}
Q(a)
\log
\frac{Q(a)}{R(a)}.
\end{equation}
The KL divergence is asymmetric by definition, such that in general \(d_{KL}(Q\parallel R) \neq d_{KL}(R\parallel Q)\). In this work, we consider the larger of the two directional divergences, ensuring that the dissimilarity always reflects the largest discrepancy between the two action distributions. This corresponds to the max-KL symmetrization~\cite{Nie19}:
\begin{equation}
\hat{d}_{KL}(P,Q)
=
\max \left\{
d_{KL}(P\parallel Q), \;
d_{KL}(Q\parallel P)
\right \}.
\end{equation}

In our setting, the distributions being compared are the state-conditional empirical action distributions. We restrict the comparison to the set \(\mathcal{S}_{ij} = \mathcal{S}_{\tau_i} \cup \mathcal{S}_{\tau_j}\) of discrete or discretized states that are visited by at least one of the two trajectories. Lack of observations also signals behavioral (dis)similarity and comparing with the union of visited states reflects that directly. For example, a trajectory $\tau$ is more similar to one with sparse observations in $\tau$'s unvisited states than to one with high decisiveness there.

Finally, the trajectory-level behavioral dissimilarity is obtained by summing the symmetrized KL divergence between the corresponding action distributions over the visited states: 
\begin{equation}
D_{ij}
=
\frac{
    \sum_{\mathbf{s}\in\mathcal{S}_{ij}}
    \hat{d}_{\text{KL}}
    \left(
        P_{\tau_i}(A\mid\mathbf{s})
        ,
        P_{\tau_j}(A\mid\mathbf{s})
    \right)
}
{
    |\mathcal{S}_i|+|\mathcal{S}_j|
}.
\label{eq:traj-dist}
\end{equation}
We divide by the summed sizes of visited states sets $|\mathcal{S}_i|$, $|\mathcal{S}_j|$ rather than their union $|\mathcal{S}_{ij}|$, as this makes the contribution of each state proportional to the number of states represented in each trajectory. Normalizing by the union size would instead assign equal weight to the states regardless of trajectory length, potentially making a short trajectory appear disproportionately similar to multiple longer trajectories. Instead, the sum-based normalization makes the measure depend on two things: how differently trajectories behave at their mutual states, and how much each trajectory's behavior diverges on the non-shared states.

\subsection{Pattern explaining}

After clustering the trajectories, the final step is to explain the resulting behavioral patterns in a clear and human-interpretable way. Since the most informative explanation depends on the problem and context, TRACE does not prescribe a single explanation format. Instead, for each cluster, TRACE provides the medoid of each cluster as a representative trajectory on which problem-specific explanations or visualizations can be built. 

The medoids provide domain experts with a concise overview of the behavioral patterns present in the trajectory set. As the trajectories with the smallest average distance to the rest of their respective clusters, they provide representative examples of the underlying behavioral patterns. By examining the medoids, experts can identify and compare distinct behavior categories and determine which patterns are most relevant to their preference of objectives. They can then further investigate the trajectories within a selected cluster when a more detailed understanding is required. In this way, TRACE supports decision making by summarizing a potentially large behavioral space into a manageable set of representative trajectories while preserving access to the underlying trajectories for further analysis.

\section{Environments}

\subsection{Deep Sea Treasure}

The Deep Sea Treasure (DST) \cite{Vam11} environment is a grid-based navigation task in which an agent controls a submarine exploring an underwater map. The state space $\mathbf{s} = (x, y) \in \mathcal{S}$, where $x, y \in \{0,1,\dots,11\}$, consists of the discrete grid coordinates of the submarine, representing its position in the environment. The action space is given by $\mathcal{A} = \{\text{up }, \text{down }, \text{left }, \text{right}\}$, corresponding to deterministic movements in the grid, subject to boundary and obstacle constraints.

This environment encompasses a multi-dimensional reward function, reflecting the multi-objective nature of the problem. At each time step, the agent receives $ \mathbf{r} = \big(r_1,\; r_2\big) $ where $r_1$ is a sparse reward obtained only when a treasure is reached, and $r_2 = -1$ penalizes each time step to encourage shorter paths. The trade-off between collecting high-value treasures and minimizing time induces a Pareto front over policies. More valuable treasures are always deeper and require more steps to be reached, therefore every shortest path to a treasure is part of this Pareto front.

To collect all the trajectories that lead to a reward with minimal steps, we use a constrained breadth-first traversal that enumerates all monotonic shortest-path trajectories from the start state $\mathbf{s}_0=(0,0)$ to every treasure state. In this context, monotonic refers to trajectories that only use the \texttt{down} and \texttt{right} movements, as \texttt{up} and \texttt{left} movements move the agent further away from the target and therefore result in longer, sub-optimal paths. The detailed algorithm can be found in Appendix~\ref{apnd:environments}. To the best of our knowledge, this is the first deterministic formalization of ground truth trajectory collection for this environment, providing analytical state-action-reward pairs for every distinct trajectory that leads to a point in the Pareto front.

\subsection{MineCart}
MineCart is an established benchmark MORL environment that models a continuous resource collection and management problem in which an agent controls a cart that navigates between resource mines and a base. Each state $s$ in the state space consists of the variables:
\begin{equation}
\mathbf{s} = \big(x, y, v, \sin(\theta), \cos(\theta), \ell_1, \ell_2 \big),
\end{equation}
where $x, y \in [0,1]$ denote the cart position, $v \in [0,1]$ its absolute velocity, $\sin(\theta), \cos(\theta) \in [-1,1]$ its orientation, and $\ell_1, \ell_2 \in [0,1.5]$ the total value of each ore currently stored, constrained by a maximum cart capacity of $1.5$. The action space is the discrete set  $\mathcal{A} = \{\text{mine, left, right, accelerate, brake, none}\}$,
which allows navigation and mining interactions. The reward function is $
\mathbf{r} = \big(r_1, r_2, r_{\text{fuel}}\big)$, where $r_1, r_2 \in [0,1.5]$ correspond to the amount of each ore delivered to the base and $r_{\text{fuel}} \in (-\infty,0]$ represents the fuel cost. Ore quantities at mine locations are sampled from mine-specific and ore-specific normal distributions. These characteristics make MineCart substantially more complex than Deep Sea Treasure, as the agent must simultaneously optimize fuel consumption and the extraction of two distinct ore types. Different combinations of ore returns therefore correspond to distinct Pareto-optimal behaviors, even when the total amount of collected ore remains identical. Furthermore, the continuous observation space and stochasticity in ore yields make the construction of a ground-truth trajectory set infeasible through exhaustive enumeration and instead require heuristic approximations based on cumulative returns rather than full state-action-reward trajectories.

\subsection{MineTrain}

To enable a systematic evaluation of trajectory clustering, we introduce a deterministic variant of the environment in which the ground-truth set of optimal trajectories can be computed analytically. This provides a controlled setting in which TRACE can be evaluated against trajectories that are guaranteed to be optimal, while also ensuring that all possible behavioral patterns are represented. The resulting ground-truth set contains high behavioral diversity, enabling us to assess how well TRACE identifies and distinguishes the different patterns.

The modified environment, called \textit{MineTrain}, introduces straight-line tracks connecting the base and mine locations. The agent may accelerate, brake, and mine while traversing these tracks, whereas cart rotation is permitted only on the base and mine locations. Stochastic mining dynamics are removed by replacing ore distributions with yields equal to the mean of the original distributions, making the set of optimal trajectories deterministic and tractable. To compute the ground-truth Pareto front, we first enumerate all feasible mine visitation sets of every possible length starting and ending at the base. Within each set, mines are ordered to minimize total traveled distance and therefore fuel consumption. Since all mine locations lie on the convex hull in the configuration we consider, optimal routes follow the same ordering as the convex hull traversal~\cite{Lar81}; both forward and reverse traversals are included for completeness. 

Next, we consider the times the cart will perform the mining action in each location. It is important to note that there is a maximum cart capacity as well as a mining fuel penalty. For this reason, a trajectory with more mining actions does not necessarily dominate one with fewer mining actions, even when both follow the same path: additional mining may increase ore returns, but it also increases fuel consumption. We therefore enumerate all combinations of mining actions that respect the cart’s capacity limit and include at least one mining action at each visited mine. Doing so excludes visiting mines where no mining takes place, which would consume fuel without increasing ore returns.

\section{Experiments}

The experiments assess whether TRACE can (i) group trajectories into behaviorally coherent clusters, (ii) capture and communicate recurring behavioral patterns through representative trajectories and complementary visualizations, and (iii) support these analyses across different environments and trajectory sources.

We ran the ground-truth algorithms in both environments and collected 3,601 trajectories for DST and 162 trajectories for MineTrain. All collected trajectories yield value vectors belonging to the Pareto front of their respective environments. In addition, we trained the IPRO algorithm using the hyperparameters reported in its original publication \cite{Rop25}. For DST, IPRO consistently recovered the full Pareto front of returns, but only a subset of the distinct optimal trajectories that attain those returns. This is expected, as multiple trajectories can achieve the same Pareto-optimal returns, while the algorithm is not intended to enumerate all such alternatives. To obtain a larger set of IPRO trajectories for clustering, we repeated the training 10 times and retained 69 distinct trajectories after removing duplicates. In contrast, the original MineCart environment is stochastic, which substantially diversifies the Pareto front. Small changes in actions can alter fuel consumption, while the collected ore values are rarely identical across runs due to the sampling of ore values from normal distributions. As a result, IPRO training on MineCart yielded 2,205 distinct trajectories whose reward vectors belong to the Pareto front. Together, these settings allow us to evaluate TRACE across complete deterministic trajectory sets, partial coverage of the Pareto front, and trajectory sets generated in stochastic environments, providing different perspectives on how behavioral clustering can support the interpretation of Pareto-optimal trajectories.

Across the experiments, we set the number of clusters to $k=5$. The choice of $k$ determines the granularity of the resulting behavioral patterns: increasing the number of clusters allows for a finer distinction between patterns, but also increases the complexity of the resulting interpretation. Since clustering is performed after trajectory collection, different values of $k$ can be evaluated without repeating the trajectory-generation process and thus with minimal computational overload, allowing for more flexibility. A sensitivity analysis of this parameter is presented in Appendix~\ref{apnd:sensitivity}.

Our results are structured in two parts: a qualitative analysis, which demonstrates how trajectory clusters can be visualized to reveal distinct strategies, and a quantitative evaluation based on metrics measuring the performance of TRACE. 

\begin{figure}
    \centering

    \begin{subfigure}{0.49\linewidth}
        \centering
        \includegraphics[width=\linewidth]{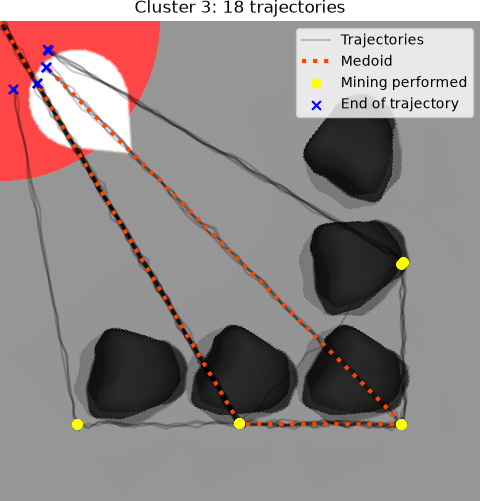}
        \caption{MineTrain (GT)}
        \label{fig:trajectory3}
    \end{subfigure}
    \hfill
    \begin{subfigure}{0.49\linewidth}
        \centering
        \includegraphics[width=\linewidth]{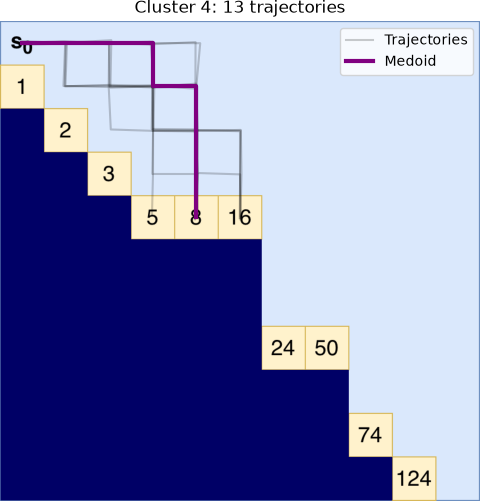}
        \caption{DST (IPRO)}
        \label{fig:trajectory4}
    \end{subfigure}
    \caption{\label{fig:cluster_grids}Cluster visualizations for MineTrain (GT) and DST (IPRO). Trajectories in semi-transparent black show distinct but similar paths, while the highlighted medoids capture the common characteristics of the cluster.}
    
\end{figure}

\begin{figure}[!t]
    \centering

    \makebox[\linewidth]{Before Clustering}
    \begin{subfigure}{0.98\linewidth}
        \centering
        \includegraphics[width=\linewidth]{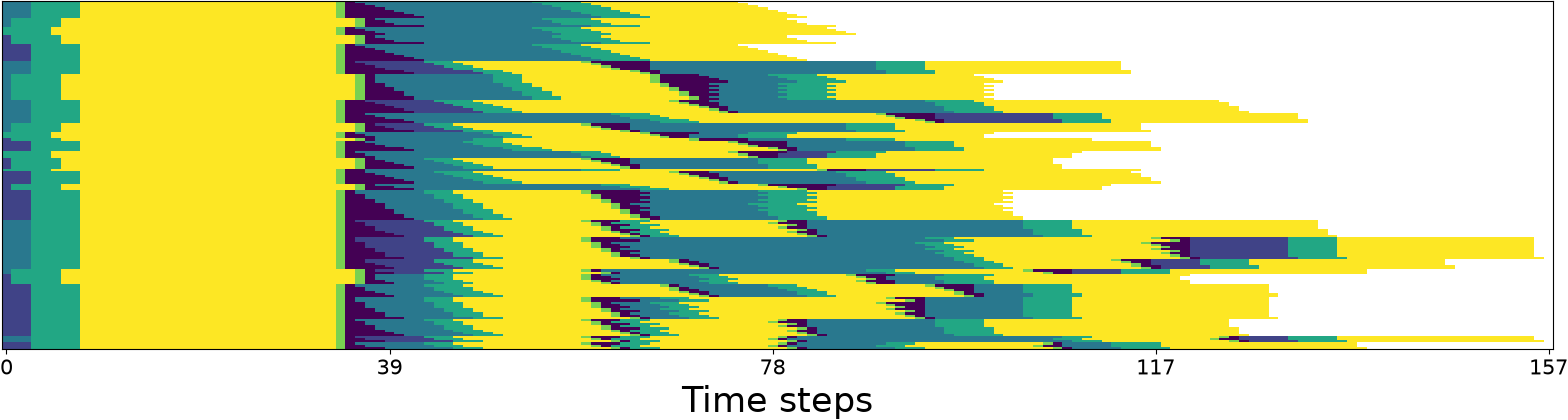}
    \end{subfigure}

    \vspace{0.5em}

    \makebox[\linewidth]{Results}
    \begin{subfigure}{\linewidth}
        \centering
        \includegraphics[width=\linewidth]{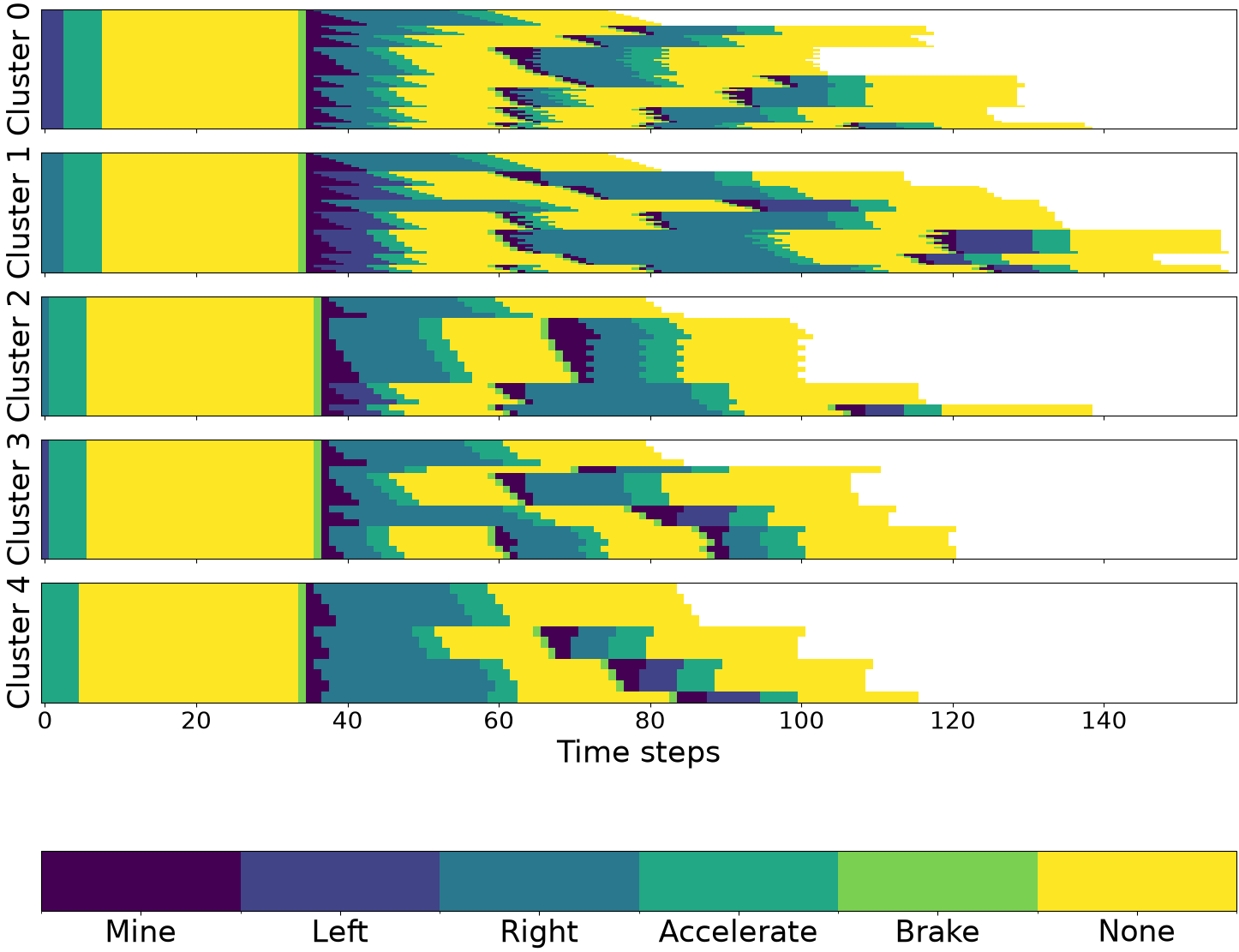}
    \end{subfigure}

    \caption{\label{fig:temporal}Temporal alignment plots, colors represent what action each trajectory (row) took at every timestep. We observe higher complexity in MineTrain's GT (top), while in the separate cluster visualizations (bottom) we notice the different patterns that TRACE identified.}
    
\end{figure}

\begin{figure}[ht!]
    \centering

    \begin{subfigure}{0.48\linewidth}
        \centering
        \includegraphics[width=\linewidth]{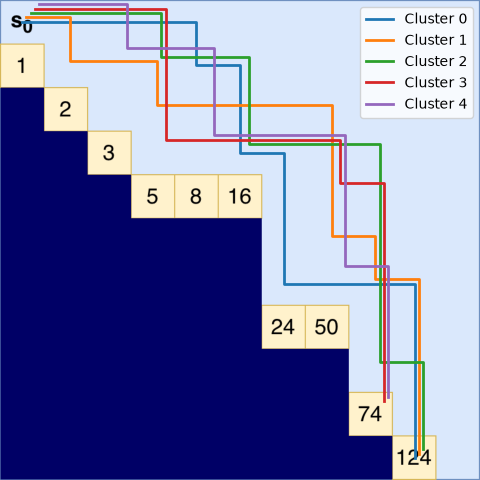}
        \caption{DST (GT)}
        \label{fig:medoid_dst_gt}
    \end{subfigure}
    \hfill
    \begin{subfigure}{0.48\linewidth}
        \centering
        \includegraphics[width=\linewidth]{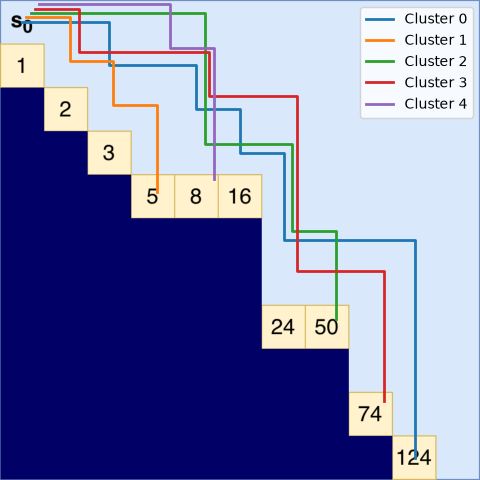}
        \caption{DST (IPRO)}
        \label{fig:medoid_dst_ipro_2}
    \end{subfigure}

    \vspace{0.5em}

    \begin{subfigure}{0.48\linewidth}
        \centering
        \includegraphics[width=\linewidth]{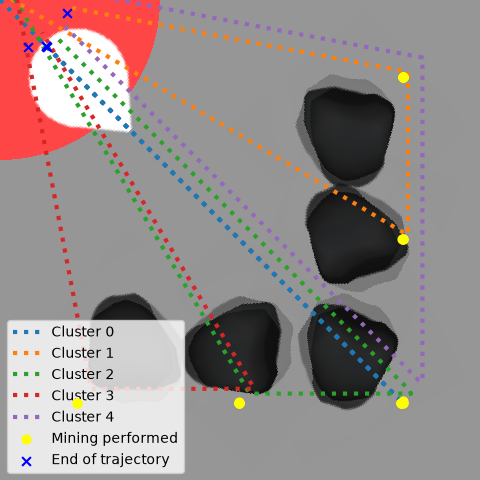}
        \caption{MineTrain (GT)}
        \label{fig:medoid_minetrain_gt}
    \end{subfigure}
    \hfill
    \begin{subfigure}{0.48\linewidth}
        \centering
        \includegraphics[width=\linewidth]{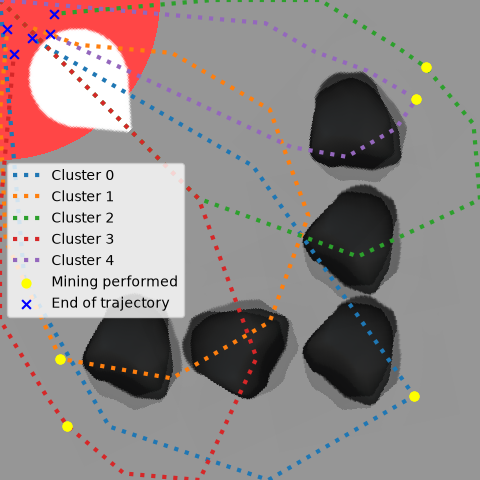}
        \caption{MineCart (IPRO)}
        \label{fig:medoid_minecart_ipro}
    \end{subfigure}

    \caption{\label{fig:medoid_grids}All medoids plotted for the four experimental settings. DST's ground truth bias towards higher treasures is visible through the medoid selection. For the remaining three settings, the medoids identify categories of behavioral patterns.}

\end{figure}

\begin{figure}
    \centering

    \includegraphics[width=0.40\linewidth]{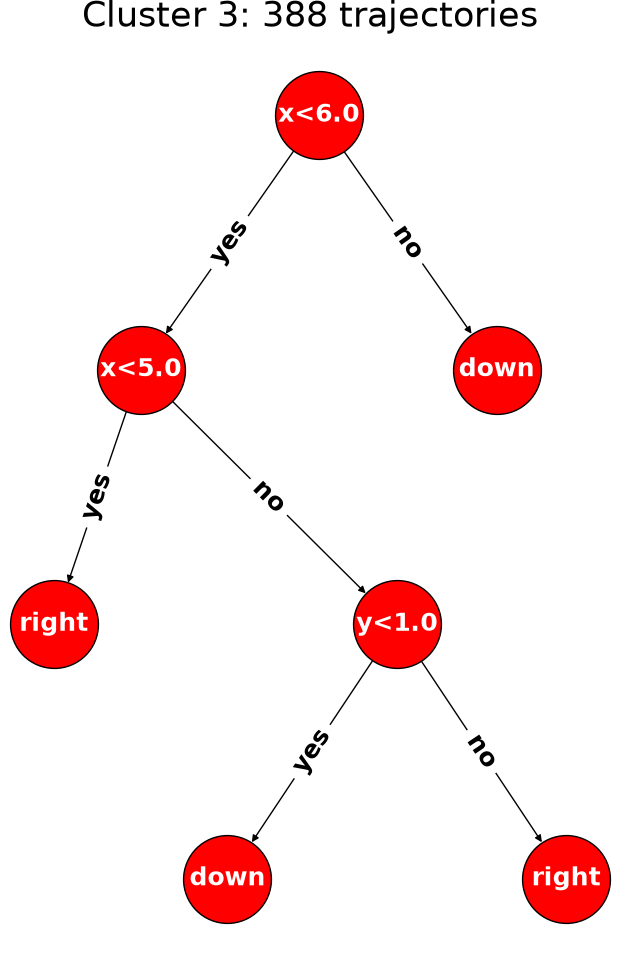}
    \includegraphics[width=0.40\linewidth]{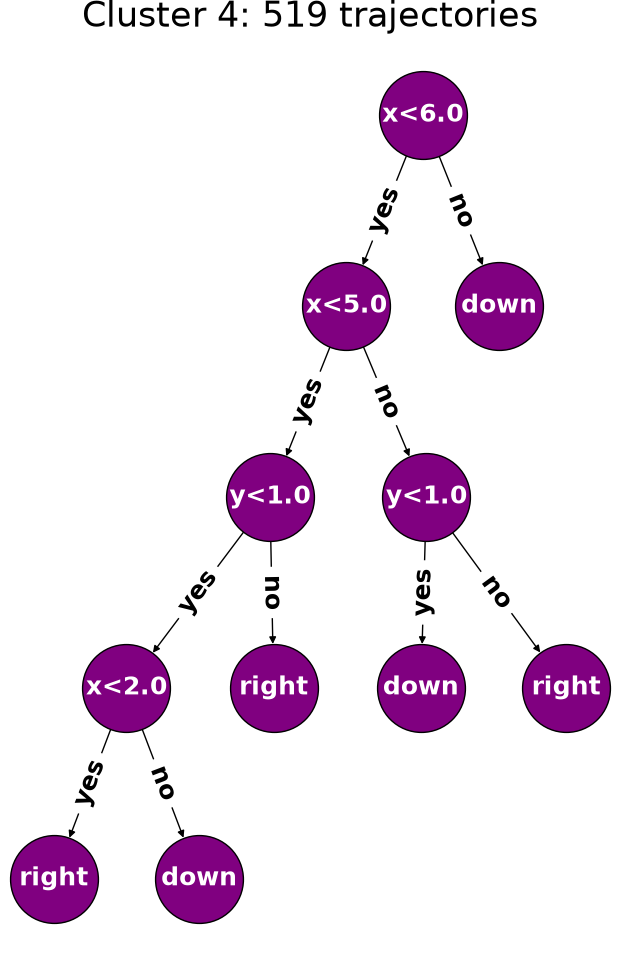}

    \caption{\label{fig:decision_tree}Two clusters’ decision trees for DST (GT). Shared nodes reflect common decisions, while additional decision points in the purple tree correspond to its more complex sequence of turns, reflected also in its respective medoid in Figure~\ref{fig:medoid_grids}.}

\end{figure}

\subsection{Qualitative analysis}

A first way to interpret the clusters is to plot, for each cluster, the trajectories on a map of the environment. This provides a spatial representation of the states visited by the trajectories within a single cluster and can be used to either understand the behavior this particular cluster captured or to compare it with the other clusters and identify differences. Such figures are most useful for navigation tasks, or when the state space has a natural spatial layout, as in grid worlds and maps. Figure~\ref{fig:cluster_grids} presents examples of such cluster visualizations for MineTrain and DST. All trajectories are plotted in semi-transparent black, with darker segments indicating greater overlap between trajectories. The highlighted medoid trajectory reflects the cluster’s common spatial pattern, with minor variations among individual trajectories. For example, in the DST cluster all trajectories lead to treasures at the same depth, while in the MineTrain cluster there is a clear pattern of visiting the middle bottom mine first.

A complementary representation for MineTrain focuses on the temporal structure of the actions taken in a trajectory, which is useful when an environment includes actions that do not have a spatial result, such as when the cart accelerates, coasts, or brakes along the same rail. For this, we use alignment graphs that represent the action selected at each timestep using an action-coded color map, also used in~\cite{Kan22} for agent behavior representation. Figure~\ref{fig:temporal} shows how clustering reveals recurring behavioral patterns that are difficult to distinguish when MineTrain’s full set of ground-truth trajectories is visualized together. We can distinguish those patterns by observing the differences between the clusters in terms of trajectory length, rotation direction and total mines visited. Notably, there is a clear clustering pattern based on the amount of rotation ('left' and 'right' actions) at the start of the trajectory. These visualizations demonstrate how trajectory-level analysis can be adapted to the characteristics of the environment, in order to provide behavioral information beyond the final reward vectors.

Additionally, Figure~\ref{fig:medoid_grids} provides a joint visualization of the medoids identified by TRACE for the four experimental settings. In both MineTrain and MineCart, behavioral patterns are easier to distinguish early in an episode, when agents leave the base and visit similar states. This overlap allows a more direct comparison of the trajectories’ state-conditioned action distributions.

For DST, the ground-truth trajectories exhibit a considerable bias towards higher treasure values. Specifically, there is only one trajectory to each of the first two treasures and two trajectories to the third treasure, compared to 2,660 trajectories reaching the highest-valued treasure. Consequently, the medoids across all clusters are concentrated in these more densely represented regions of the ground truth. Nevertheless, the medoids exhibit distinct behaviors in the upper-left part of the grid, capturing the different paths an agent can follow to reach the same reward. In contrast, the IPRO trajectory set contains a more balanced distribution of trajectories across the different treasure locations, resulting in more diverse medoids. In all settings, the medoids give a compact first overview of the clusters by highlighting one representative trajectory per cluster, after which individual clusters can be examined with the more detailed representations of Figure~\ref{fig:cluster_grids} and \ref{fig:temporal}.

Decision trees represent a cluster's behavioral pattern as a sequence of conditional statements, as illustrated in Figure~\ref{fig:decision_tree}. Unlike the plots above, a decision tree does not require the state space to have a spatial layout. In this representation, states are denoted as decision variables with binary decisions and leaves correspond to actions. For a given state, the tree predicts the action typically taken within the cluster, thus providing a different perspective on the comparison of cluster patterns. To derive them, we follow a greedy decision-tree induction strategy similar to ID3~\cite{Quin86}, recursively selecting the feature and split point that most effectively separates the action distributions according to their entropy (Appendix~\ref{apnd:decision_trees}). In the illustration, the red cluster's conditional statements are shared with the purple cluster, while the latter contains additional decision points and therefore a more complex sequence of decisions. This difference is also reflected in their respective medoids in Figure~\ref{fig:medoid_grids}: both trajectories follow similar paths to reach the treasure, but the purple medoid makes more turns along the way.

Overall, the qualitative analysis shows that TRACE produces behaviorally coherent clusters whose patterns can be summarized through representative trajectories and complementary visualizations. The examples further demonstrate that these representations can be adapted to the characteristics of different environments and trajectory sources, providing a flexible basis for interpreting the behavioral patterns identified by the clustering.

\subsection{Quantitative metrics}

\begin{figure}[!t]
    \centering

    \begin{subfigure}{0.47\linewidth}
        \centering
        \includegraphics[width=\linewidth]{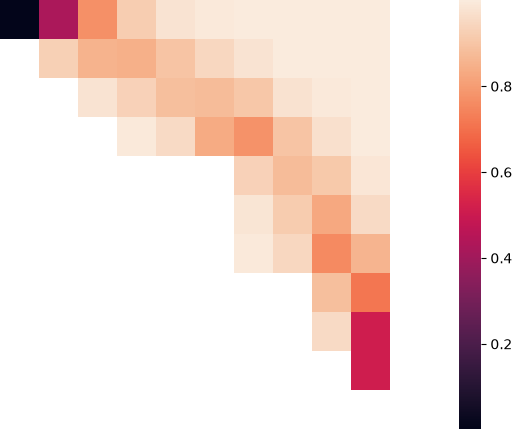}
        \caption{Before clustering}
    \end{subfigure}
    \hfill
    \begin{subfigure}{0.47\linewidth}
        \centering
        \includegraphics[width=\linewidth]{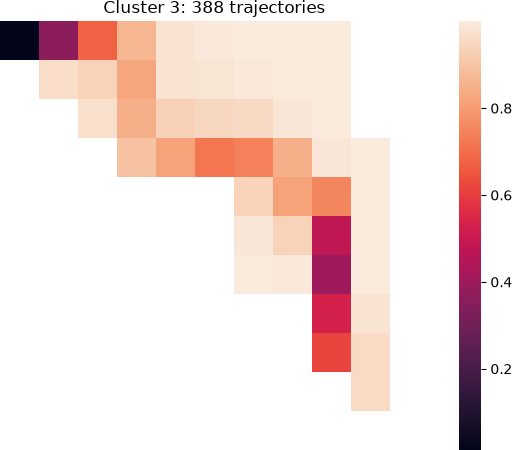}
        \caption{Cluster example}
    \end{subfigure}

    \caption{\label{fig:heatmap}Heatmap of entropy per state before (left) and after (right) clustering for DST (GT). Unvisited states are shown in white. Clustering achieves lower entropy overall, while the states of the medoid tend to have the lowest. The pronounced differences at the beginning and end of the medoid indicate that these parts of the trajectories are where the clustering most strongly distinguishes the behavioral patterns.}

\end{figure}

To enable a quantitative comparison between different trajectory partitioning methods, we use two metrics to evaluate clusters: \emph{medoid distance} and \emph{entropy of visited states}.

Medoid distance measures the average distance, as defined in Subsection~\ref{subsc:clustering}, between the trajectories of a cluster and the chosen medoid. Formally, let a cluster \(i\) contain trajectories \(\mathcal{T}_i=\{\tau_0, \dots \}\) and \(\tau_m \in \mathcal{T}_i\) be the medoid of said cluster, then we compute the medoid distance using Eq.~\ref{eq:traj-dist} as:
\begin{equation}
    M_i = \frac{1}{|\mathcal{T}_i|} \sum_{\tau \in \mathcal{T}_i} D_{i, m}
\end{equation}

Lower medoid distance means that the trajectories of a cluster lie, on average, closer to its medoid, i.e., that the cluster is tighter and the medoid represents its members more closely.

Entropy measures the amount of information in a random draw from the distribution at hand and equals 1 for uniform distribution and 0 for entirely decisive distributions. In the context of action distributions, entropy can quantify how decisively an action is taken at a certain state. We evaluate it only on the set of states visited by a cluster $i$:
\begin{equation}
    \mathcal{V}_i = \{ \mathbf{s} \in \mathcal{S} \mid \exists \tau \in \mathcal{T}_i: \mathbf{s} \in \tau\}.
\end{equation}
To this end, we extend the concept of state-aware action distributions to consider the trajectories that make up cluster $i$:
\begin{equation}
    \hat{p}_{k, i} (a_k\mid\mathbf{s}) = \frac{1}{|\mathcal{T}_i|} \sum_{\tau \in \mathcal{T}_i} p_{k, \tau}(a_k \mid \mathbf{s}).
\end{equation}
Then, the average entropy of visited states is defined as:
\begin{equation}
    \hat{H}_i = \frac{1}{|\mathcal{V}_i|} \sum_{\mathbf{s} \in \mathcal{V}_i}  H(\hat{P}_i(A \mid \mathbf{s}))
\end{equation}
where $H$ is the entropy of each action distribution (Appendix~\ref{apnd:metrics}).

In Figure~\ref{fig:heatmap}, we visualize state-entropy as a heatmap showing all visited states for the full trajectory set and for one example cluster. We observe lower values after clustering and an alignment between the cluster's most decisive states and the states visited by the medoid trajectory. This match was verified across experiments (see Appendix~\ref{apnd:experiments}), and it shows that the medoid trajectory reflects the cluster’s main behavioral patterns.

Table~\ref{tab:metrics} summarizes the results for the evaluation metrics across all experimental settings, including a random label clustering as an ablation reference point. These results show that behavioral clustering lowers both the mean distance to the medoids and the mean entropy of state-conditioned action distributions, though the extent of these reductions varies across settings. TRACE outperforms random clustering in every evaluated setting, achieving greater reductions of the average medoid distance.

\begin{table*}
    \centering
    \begin{tabular}{llll}
        \hline
        Setting  & Method & Med. Dist. $M$ ($\downarrow$) & Entr. $\hat{H}$ ($\downarrow$)\\
        \hline
             & TRACE & \textbf{0.23 $\pm$ 0.02} & \textbf{0.8250 $\pm$ 0.0177}\\
        
        DST (GT) & No clustering & - & 0.8830 $\pm$ 0.0 \\
        
          & Random & 0.72 $\pm$ 0.11 & 0.8787 $\pm$ 0.0035  \\
        \hline
             & TRACE & \textbf{0.30 $\pm$ 0.04} & \textbf{0.8142 $\pm$ 0.0265}\\
        
        DST (IPRO) & No clustering & - & 0.9318 $\pm$ 0.0 \\
        
          & Random & 0.65 $\pm$ 0.14  & 0.9039 $\pm$ 0.0189  \\
        \hline
        
         & TRACE & \textbf{0.53 $\pm$ 0.04} & \textbf{0.9636 $\pm$ 0.0244} \\
        MT (GT)  & No clustering & - & 0.9987 $\pm$ 0.0 \\
          & Random & 0.79 $\pm$ 0.02 & 0.9938 $\pm$ 0.0010 \\
        \hline
         & TRACE & \textbf{0.45 $\pm$ 0.09} & \textbf{0.9797 $\pm$ 0.0180}\\
        MC (IPRO) & No clustering & - & 0.9989 $\pm$ 0.0 \\
         & Random & 0.82 $\pm$ 0.003 & 0.9977 $\pm$ 0.0001 \\
        
        \hline
    \end{tabular}
    \caption{TRACE lowers the mean entropy and mean distance to the medoid across all environments and trajectory sets, compared to no clustering and random label assignment.}
    \label{tab:metrics}
\end{table*}

\section{Discussion}
Current MORL algorithms are designed to uncover the Pareto front of rewards. This reveals the achievable trade-offs between objectives, but it does not necessarily capture all sets of actions that achieve those rewards. A decision maker may prefer one policy over another despite achieving the same rewards, which may indicate that the reward functions do not capture all aspects of behavior relevant to their preferences. Examining differences between such policies through trajectory-based analyses can help reveal these additional preferences and motivate the inclusion of new objectives. More generally, this suggests that MORL algorithms should consider not only the set of Pareto-optimal rewards, but also the diversity of policies that achieve them, as distinct behaviors provide additional valuable information. In this work, we have used ground truth trajectory sets alongside state-of-the-art MORL algorithms, so we can capture all the possible behavioral patterns. For more complex environments, this is not possible, as exhaustively searching for all optimal trajectories becomes intractable.

The k-medoids clustering algorithm used in this work has a slight bias towards making equally sized clusters. In the case of the ground truth trajectories of DST, this makes most medoids lead to the higher value rewards. While it may be tempting to incorporate rewards directly into trajectory clustering to ensure balanced coverage, it risks grouping together substantially different behaviors that yield the same rewards. Such behavioral differences are important to decision makers and should not be discarded. For example, in MineCart, mining at the bottom-left and top mines can yield very similar ore returns as mining only the middle mine, despite representing clearly different behaviors. Future work could reduce this sensitivity to trajectory density, for instance by weighting each trajectory inversely to the number of trajectories attaining the same return. We would prefer such approaches over learned representations, as these can obscure why certain trajectories are grouped together.

\section{Conclusion}
We present TRACE, a novel methodology that clusters trajectories using behavioral features into groups of distinct patterns with the goal of supporting decision makers in interpreting MORL policies. We extended existing MORL benchmark environments with ground truth solutions to better support explainability analysis and evaluation. Through experiments across varying settings, including stochastic environments and incomplete sets of trajectories, we evaluate our method's ability to group together trajectories with similar behaviors, while also providing different qualitative approaches to capture visually and analyze the emergent patterns.

\section*{Acknowledgments}
This research acknowledges funding from the Flemish Government through the AI Research Program. The work was carried out as part of the inter-university project ``Artificial Intelligence and Epidemic Modeling to Prepare Hospitals for the next Respiratory Pathogen with Pandemic Potential (ANTICIPATE)'', a collaboration between VUB, UAntwerp, and UZ Brussel. This project is funded by the Research Foundation – Flanders (FWO) through its Strategic Basic Research (SBO) programme (S002626N). P.L. gratefully acknowledges support from the Research council of the Vrije Universiteit Brussel (OZR-VUB, via grant number OZR3863BOF), and from FWO through the fundamental research project programme (grant number G059423N).

\bibliographystyle{plainnat} 
\bibliography{ref}

\newpage
\ 
\newpage
\appendix
\section*{\huge Appendices}

\section{Implementation details} \label{apnd:environments}

\subsection{Ground truth algorithms}

Pseudo-code algorithms for the collection of the ground truth trajectory sets are presented in Algorithm~\ref{alg:dst_paths} for DST and Algorithm~\ref{alg:minetrain_gt} for MineTrain. For the latter, fuel-efficient acceleration strategies are derived analytically. As in the original environment, each timestep corresponds to a fuel penalty of $\texttt{FUEL\_IDLE}=0.005$, and each acceleration action to an additional penalty of $\texttt{FUEL\_ACC}=0.025$ while increasing speed by $\texttt{SPEED\_ACC}=0.0075$. Intuitively, it might not be optimal in terms of fuel consumption to accelerate once and take the idle fuel penalty a lot of times, while it may also be redundant to spend too much fuel on acceleration. Therefore, for a track of length $l$, there exists an optimal number of acceleration steps $k_{opt}\in\mathbb{N}$ minimizing fuel consumption. We assume that starting speed is zero, and try all the scenarios for $k = \{1, 2,\dots k_{max}\}$, where $k_{max}$ expresses the maximum number of acceleration steps that can be taken to fully traverse the track. We retain only the paths that lead to non-dominated value vectors.

\begin{algorithm}[ht!]
\caption{DST Ground Truth}
\label{alg:dst_paths}

\textbf{Input}: MOMDP $\mathcal{M} = (\mathcal{S}, \mathcal{A}, T, R)$, start state $\mathbf{s}_0 \in \mathcal{S}$\\
\textbf{Output}: Ground truth optimal trajectories set $\mathcal{G}$

\begin{algorithmic}[1]

\STATE Compute the least steps $d(\mathbf{s}_0)$ from $\mathbf{s}_0$ to all states $\mathbf{s} \in \mathcal{S}$.

\STATE Identify the set of treasure states:
\[\mathcal{S}_{tr} =
\{ \mathbf{s} \in \mathcal{S} \mid (r_1, r_2) = R(\mathbf{s}, \cdot),\ r_1 > 0 \}\]

\STATE Initialize $\mathcal{G} \gets \emptyset$
\STATE Initialize candidate trajectory set $\mathcal{G}_c \gets \{ (\mathbf{s}_0) \}$

\WHILE{$\mathcal{G}_c \neq \emptyset$}

    \STATE Remove a trajectory $\tau = (\mathbf{s}_0, \dots, \mathbf{s}_n)$ from $\mathcal{G}_c$

    \IF{$\mathbf{s}_n \in \mathcal{S}_{tr}$}
        \STATE Add $\tau$ to $\mathcal{G}$
    \ELSE
        \STATE Compute valid actions $\mathcal{A}(\mathbf{s}_n)$
        \FOR{each $a \in \mathcal{A}(\mathbf{s}_n)$}
            \STATE $\mathbf{s}_{n+1} \gets T(\mathbf{s}_n, a)$
            \IF{$d(\mathbf{s}_{n+1}) = d(\mathbf{s}_n) + 1$}
                \STATE $\tau' \gets (\mathbf{s}_0, \dots, \mathbf{s}_n, \mathbf{s}_{n+1})$
                \STATE Add $\tau'$ to $\mathcal{G}_c$
            \ENDIF
        \ENDFOR
    \ENDIF

\ENDWHILE

\STATE \textbf{return} $\mathcal{G}$

\end{algorithmic}
\end{algorithm}

\begin{algorithm}[ht!]
\caption{MineTrain Ground Truth}
\label{alg:minetrain_gt}

\textbf{Input}: MOMDP $\mathcal{M} = (\mathcal{S}, \mathcal{A}, T, R)$\\
\textbf{Output}: Ground truth optimal trajectories set $\mathcal{G}$

\begin{algorithmic}[1]

\STATE Initialize $\mathcal{G} \gets \emptyset$

\STATE Identify the base state $\mathbf{s}_b$ and set of mines $M=\{m_1,\dots,m_k\}$.

\STATE Determine the available ore at each mine: $O = (o_{m_1},\dots,o_{m_k})$

\STATE Generate all candidate mine visitation paths $\mathcal{P}$ by enumerating all subsets of $M$ and finding a shortest visitation order for each.

\FOR{each path $p = (\mathbf{s}_b, m_1, \dots, \mathbf{s}_b) \in \mathcal{P}$}

\STATE Generate all feasible mining action combinations
$\mathcal{K} \gets
\left\{
\mathbf{k} \in \mathbb{N}_{\geq 1}^{|p|}
\;\middle|\;
\sum_{m_i \in p} k_{m_i} o_{m_i} \leq C
\right\}$, considering cart capacity $C$.

\FOR{each $\mathbf{k} = (k_{m_1},\dots) \in \mathcal{K}$}

    \STATE Initialize trajectory $\tau \gets (\mathbf{s}_b)$

    \FOR{each consecutive pair $(m_i,m_{i+1})$ in $p$}

        \STATE Determine the direction of the track from $m_i$ to $m_{i+1}$.

        \STATE Rotate the cart towards the track direction.

        \STATE Accelerate the cart for the fuel-efficient number of steps.

        \STATE Move along the track until reaching $m_{i+1}$.

        \STATE Brake the cart.

        \STATE Mine $k_{m_{i+1}}$ times.

        \STATE Append the resulting states, actions, and rewards to $\tau$.
        
    \ENDFOR

    \STATE Add $\tau$ to $\mathcal{G}$

\ENDFOR

\ENDFOR

\STATE \textbf{return} $\mathcal{G}$

\end{algorithmic}
\end{algorithm}

\subsection{Decision trees} \label{apnd:decision_trees}

\begin{figure}[htbp]
    \centering

    \makebox[\linewidth]{DST (IPRO)}
    \vspace{0.5em}

    \begin{subfigure}{0.48\linewidth}
        \centering
        \includegraphics[height=5cm]{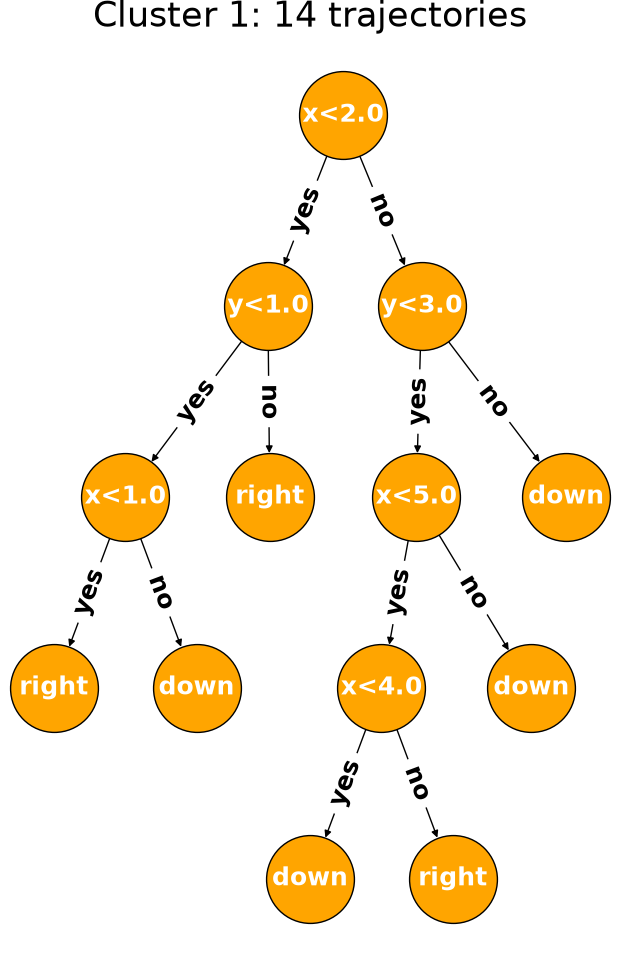}
    \end{subfigure}
    \hfill
    \begin{subfigure}{0.48\linewidth}
        \centering
        \includegraphics[height=5cm]{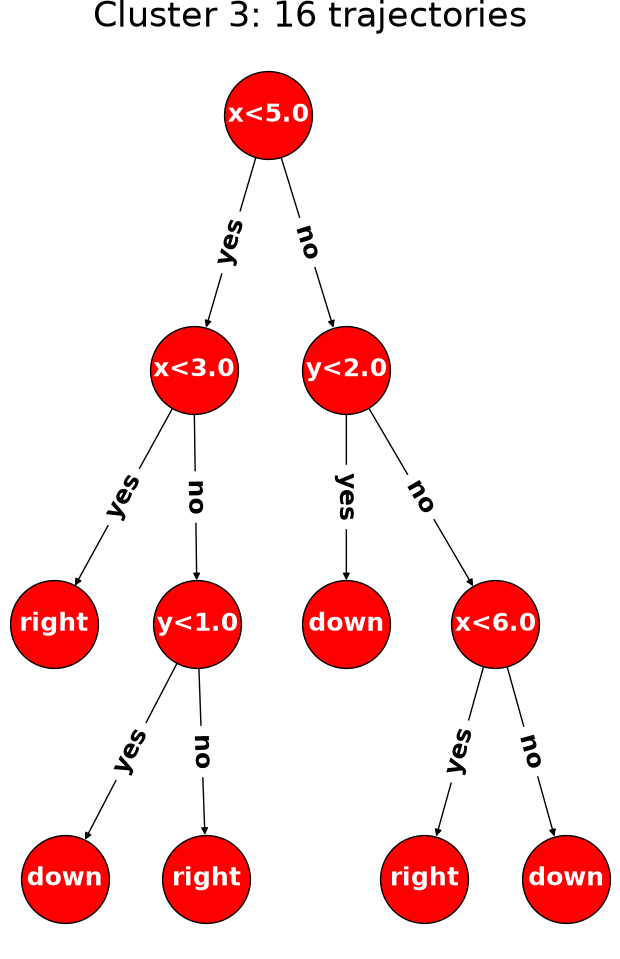}
    \end{subfigure}

    \vspace{0.5em}
    \makebox[\linewidth]{MT (GT)}
    \vspace{0.5em}

    \begin{subfigure}{0.48\linewidth}
        \centering
        \includegraphics[height=5cm]{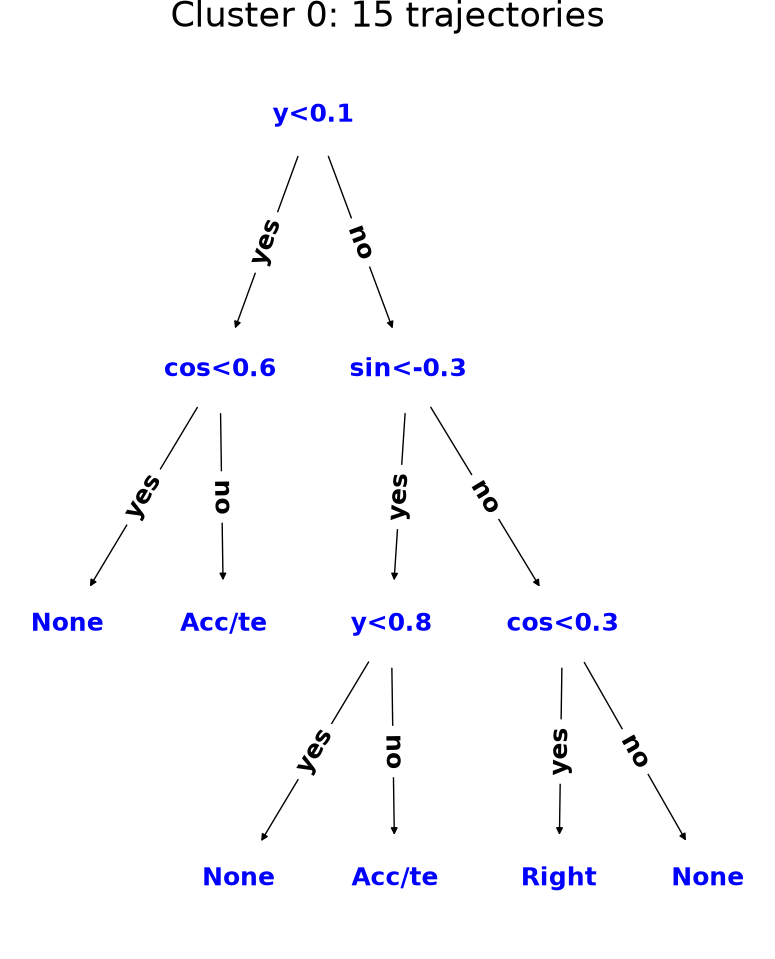}
    \end{subfigure}
    \hfill
    \begin{subfigure}{0.48\linewidth}
        \centering
        \includegraphics[height=5cm]{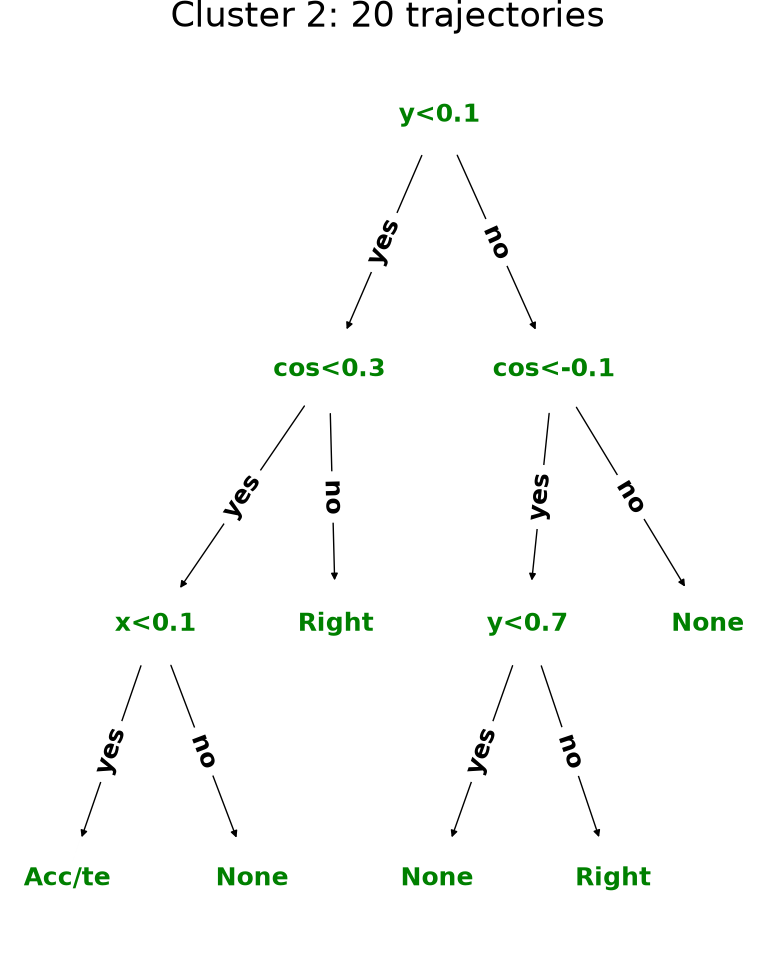}
    \end{subfigure}

    \vspace{0.5em}
    \makebox[\linewidth]{MC (IPRO)}
    \vspace{0.5em}

    \begin{subfigure}{0.48\linewidth}
        \centering
        \includegraphics[height=5cm]{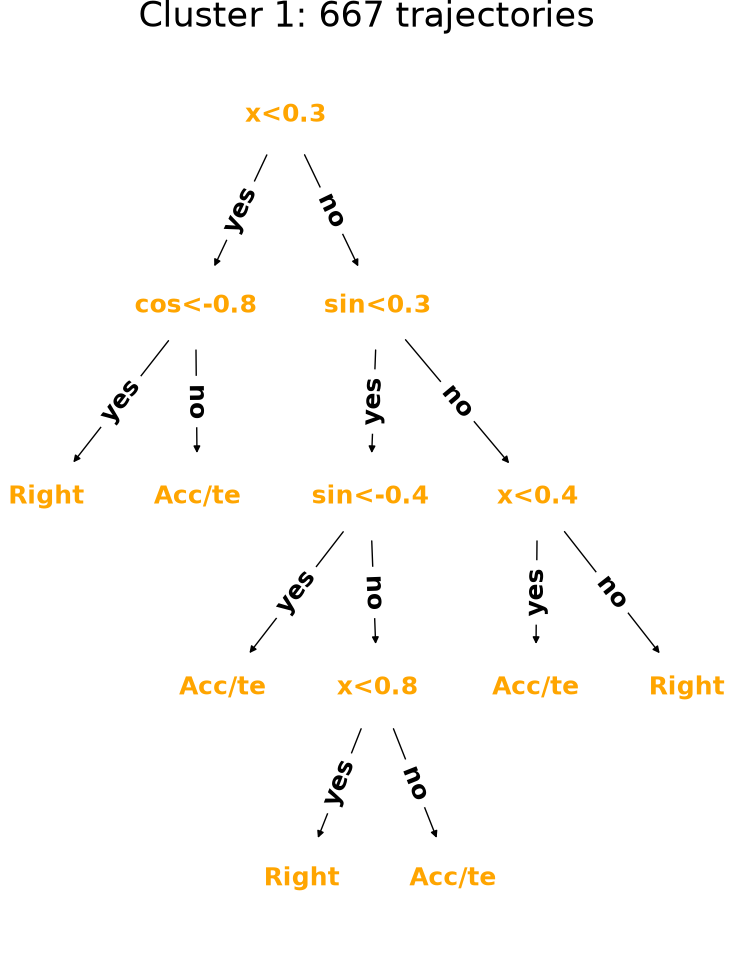}
    \end{subfigure}
    \hfill
    \begin{subfigure}{0.48\linewidth}
        \centering
        \includegraphics[height=5cm]{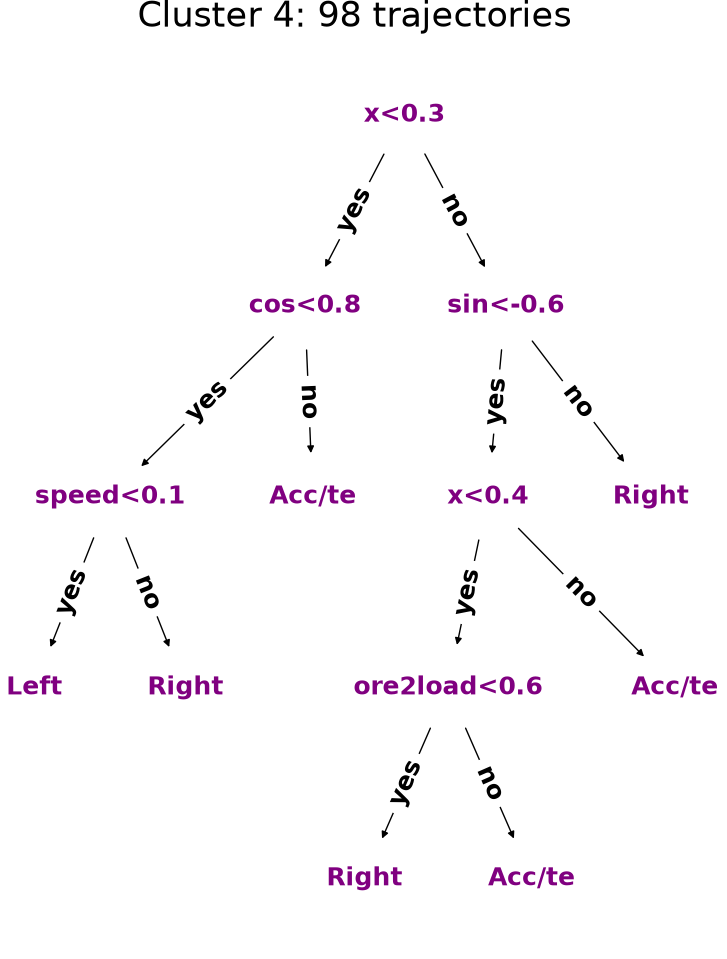}
    \end{subfigure}
    \caption{\label{fig:apnd_decision_trees}Examples of decision trees.}
    
\end{figure}

Algorithm~\ref{alg:decision_tree} and~\ref{alg:make_node} show an abstract overview of the recursive process we use to create the policy decision trees, used for behavior explanations. It is based on a greedy approach that always picks the feature and split point that reduce entropy the most. We show more examples of decision trees on the different experimental settings in Figure~\ref{fig:apnd_decision_trees}, while the full set of figures can be reproduced using the provided code.

\begin{algorithm}[ht!]

\caption{Decision Tree Construction}
\label{alg:decision_tree}

\textbf{Input}: Trajectory cluster $C$, maximum tree depth $D$

\textbf{Output}: Decision tree $T$

\begin{algorithmic}[1]

\STATE $\mathcal{S} \gets$ all visited states from trajectories in $C$

\STATE $\mathcal{N} \gets$ action counts per state in $\mathcal{S}$

\STATE $\mathcal{R} \gets$ observation bounds of the environment per dimension.

\STATE Initialize depth $d \gets 0$

\STATE $T \gets$ \textsc{MakeNode}$(\mathcal{S}, \mathcal{N}, \mathcal{R}, d, D)$

\STATE \textbf{return} $T$

\end{algorithmic}
\end{algorithm}

\begin{algorithm}[ht!]

\caption{Make Node} \label{alg:make_node}

\textbf{Input}: States $\mathcal{S}$, action counts $\mathcal{N}$, feature ranges $\mathcal{R}$, depth $d$, and maximum depth $D$

\textbf{Output}: Tree node $T$

\begin{algorithmic}[1]

\STATE Compute the total action counts in $\mathcal{N}$.

\IF{$d \geq D$ \textbf{or} only one non-zero action count}

    \STATE Create a leaf node $T_{leaf}$ with the most frequent action.

    \STATE \textbf{return} $T_{leaf}$

\ENDIF

\STATE Find the best split feature $f$ and value $v$

\IF{$f$ is None or $v$ is None}

    \STATE Create a leaf node $T_{leaf}$ with the most frequent action.

    \STATE \textbf{return} $T_{leaf}$

\ENDIF

\STATE Partition $\mathcal{S}$ to $\mathcal{S}_{yes}$ and $\mathcal{S}_{no}$ based on $f,v$

\STATE Partition $\mathcal{N}$ to $\mathcal{N}_{yes}$ and $\mathcal{N}_{no}$ based on $f,v$

\STATE Partition $\mathcal{R}$ to $\mathcal{R}_{yes}$ and $\mathcal{R}_{no}$ based on $f,v$

\STATE $T_{yes} \gets$ \textsc{MakeNode}$(\mathcal{S}_{yes}, \mathcal{N}_{yes}, \mathcal{R}_{yes}, d+1, D)$

\STATE $T_{no} \gets$ \textsc{MakeNode}$(\mathcal{S}_{no}, \mathcal{N}_{no}, \mathcal{R}_{no}, d+1, D)$

\STATE Create a split node $T$ using feature $f$ and split value $v$

\STATE Attach $T_{yes}$ and $T_{no}$ as child nodes

\STATE \textbf{return} T

\end{algorithmic}

\end{algorithm}

\subsection{Metrics} \label{apnd:metrics}

For the quantitative evaluation of TRACE, we use state entropy to measure the decisiveness of a state-conditioned action distribution. Given a state $\mathbf{s}$ and action distribution $P(A\mid\mathbf{s})$, its normalized entropy is defined as:

\small{
\begin{equation}
    H\bigl(P_\tau(A\mid\mathbf{s})\bigr)
    =
    -\frac{\sum_{a_k\in\mathcal{A}}
    p_{k,\tau}(a_k\mid\mathbf{s})
    \log p_{k,\tau}(a_k\mid\mathbf{s})}{\log|\mathcal{A}|}.
\end{equation}
}

\section{Additional experiments} \label{apnd:experiments}

\subsection{Figures}

\begin{figure}[ht!]
    \centering

    \makebox[\linewidth]{Before Clustering}
    
    \begin{subfigure}{\linewidth}
        \centering
        \includegraphics[width=\linewidth]{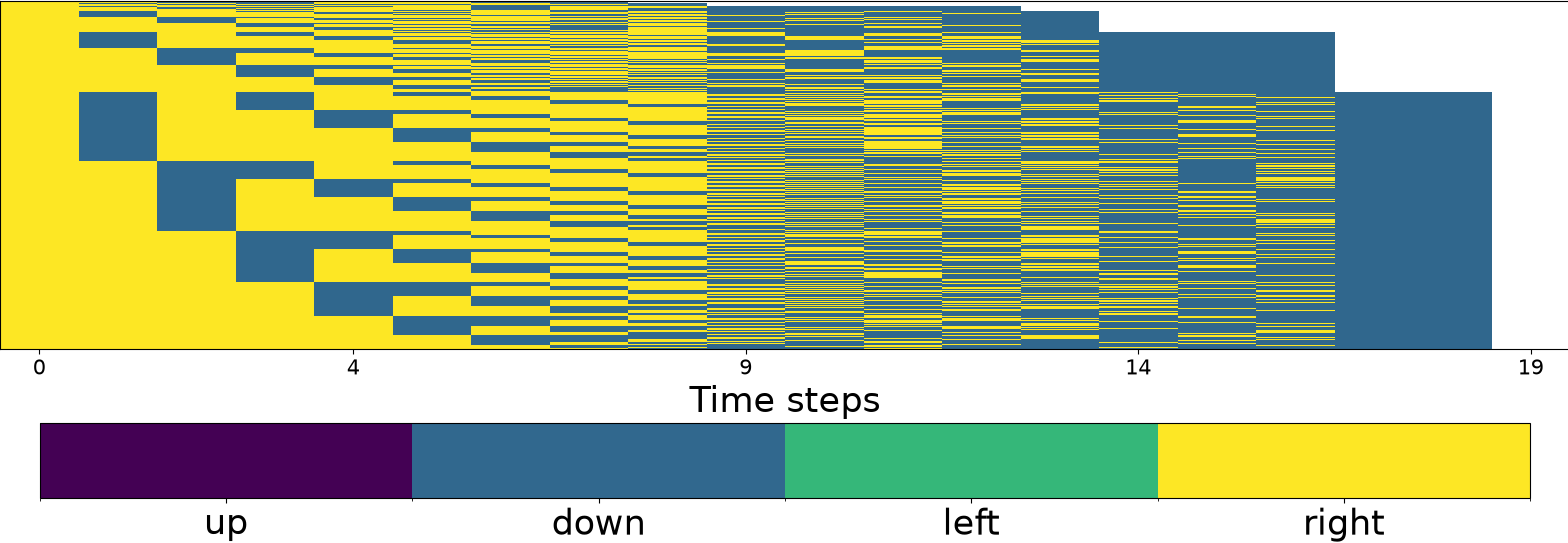}
    \end{subfigure}
    
    \makebox[\linewidth]{Results}
    
    \begin{subfigure}{\linewidth}
        \centering
        \includegraphics[width=\linewidth]{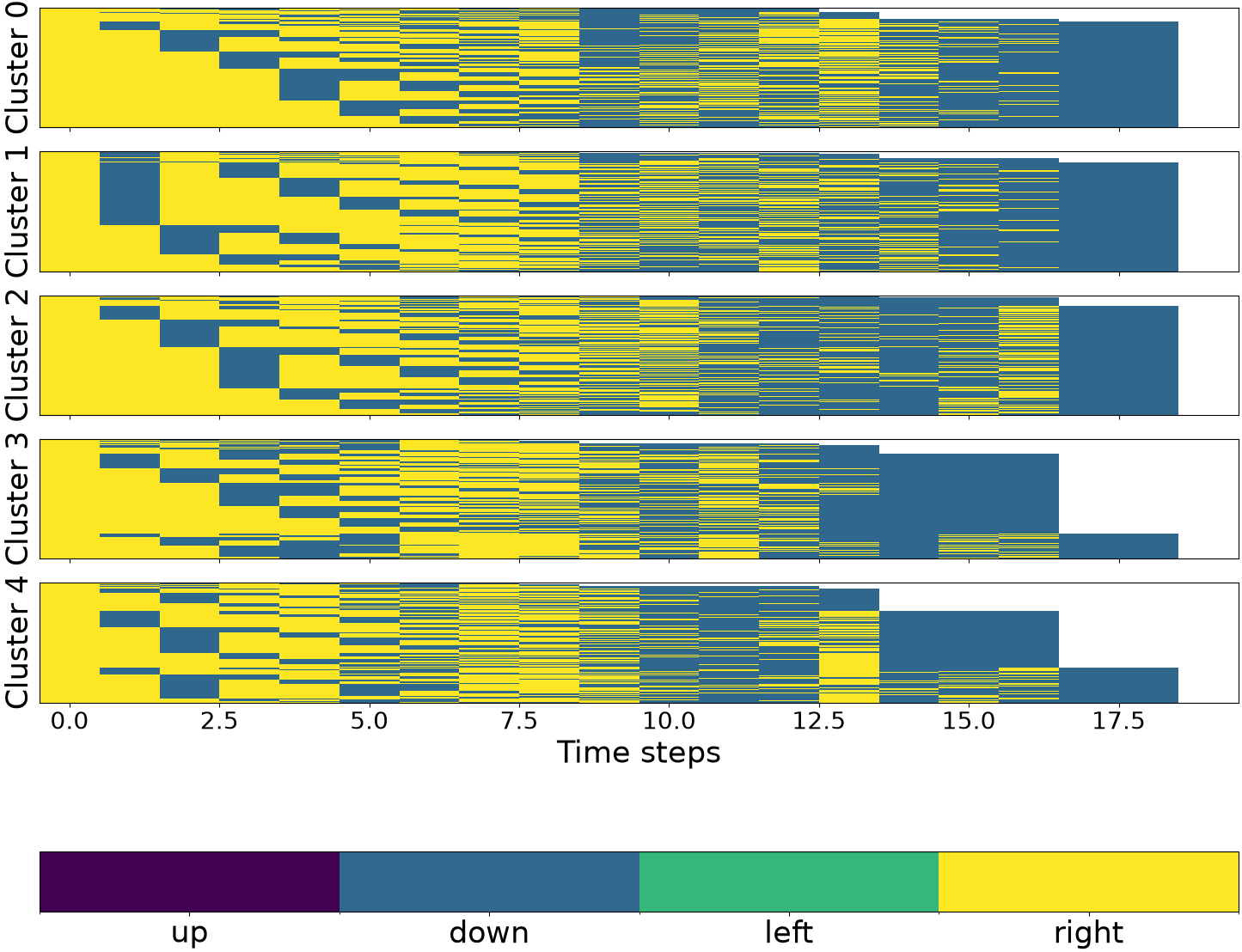}
    \end{subfigure}
    \caption{\label{fig:apnd_temporal}Temporal alignment plot for DST (GT).}
\end{figure}

\begin{figure}[ht!]
    \centering

    \begin{subfigure}{0.48\linewidth}
        \centering
        \includegraphics[width=\linewidth]{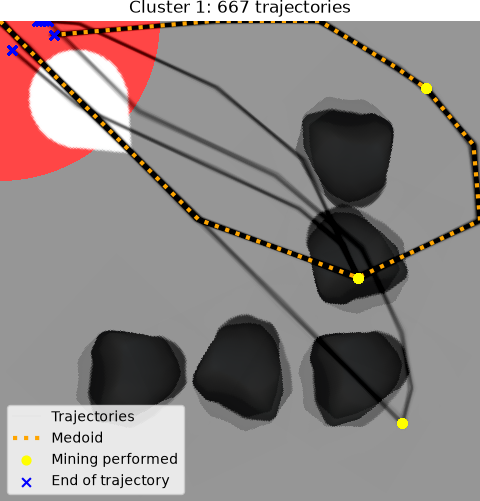}
        \caption{MineCart (IPRO)}
    \end{subfigure}
    \hfill
    \begin{subfigure}{0.48\linewidth}
        \centering
        \includegraphics[width=\linewidth]{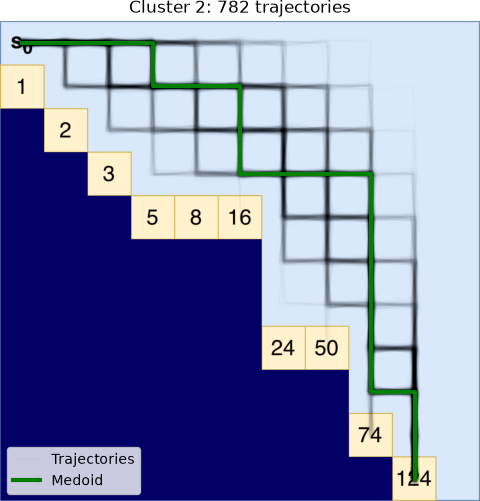}
        \caption{DST (GT)}
    \end{subfigure}

    \caption{\label{fig:apnd_clusters}Clusters with medoids for the other two experimental settings.}
    
\end{figure}

Both the qualitative and quantitative experiments can be reproduced using the provided code, which also enables the generation of additional visualizations. We provide several examples in this appendix. Figure~\ref{fig:apnd_temporal} illustrates the temporal alignment of trajectories for DST (GT), both for the complete trajectory set and after clustering. Figure~\ref{fig:apnd_clusters} shows example clusters for the MineCart (IPRO) and DST (GT) settings, with trajectories displayed semi-transparently and the corresponding medoids highlighted.

\begin{figure}[ht!]
    \centering
    
    \makebox[\linewidth]{DST (GT)}
    \vspace{0.5em}
    \begin{subfigure}{0.47\linewidth}
        \centering
        \includegraphics[height=3.7cm]{figs/heatmaps/heatmap_example.png}
    \end{subfigure}
    \hfill
    \begin{subfigure}{0.47\linewidth}
        \centering
        \includegraphics[height=3.7cm]{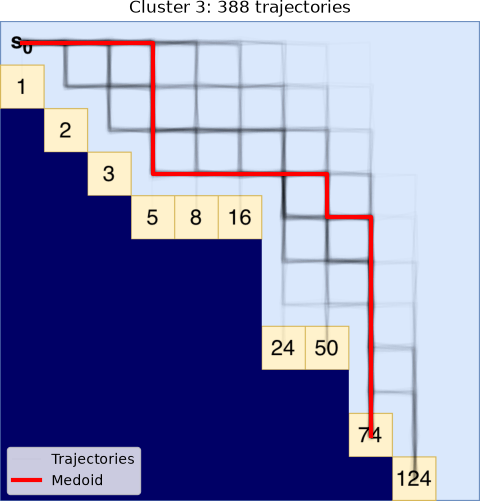}
    \end{subfigure}
    \vspace{0.5em}

    \makebox[\linewidth]{DST (IPRO)}
    \vspace{0.5em}
    \begin{subfigure}{0.47\linewidth}
        \centering
        \includegraphics[height=3.7cm]{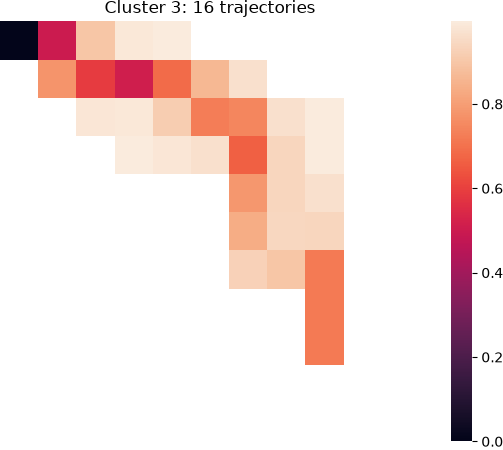}
    \end{subfigure}
    \hfill
    \begin{subfigure}{0.47\linewidth}
        \centering
        \includegraphics[height=3.7cm]{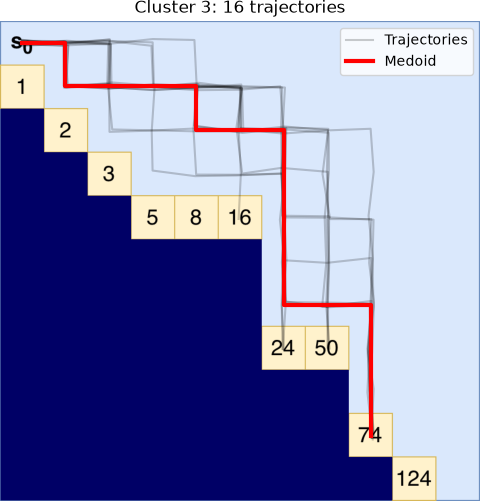}
    \end{subfigure}
    \vspace{0.5em}
    \caption{\label{fig:apnd_heatmap}Examples of cluster heatmaps for the DST environment with the respective trajectory grid, highlighting alignment between the medoid and the most decisive states.}

\end{figure}

\subsection{Clustering sensitivity analysis} \label{apnd:sensitivity}

\begin{figure}[ht!]
    \centering

    \begin{subfigure}{\linewidth}
        \centering
        \includegraphics[width=\linewidth]{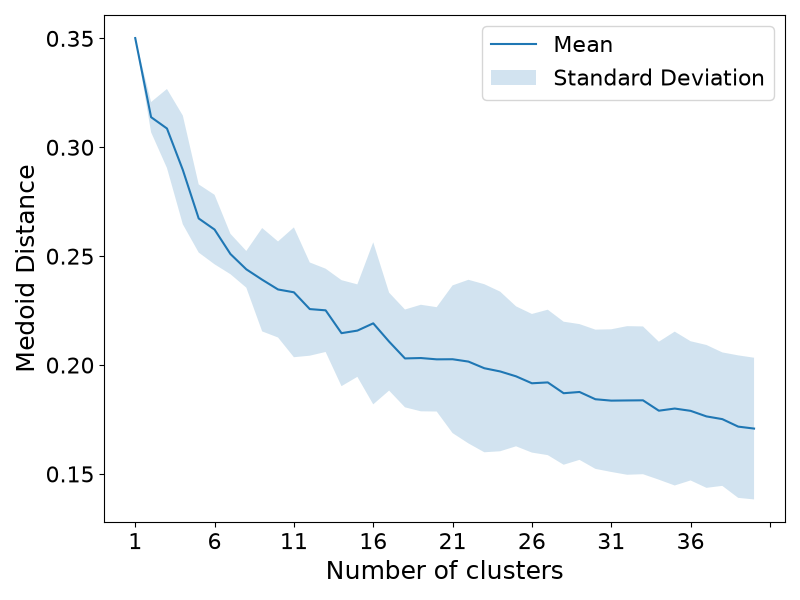}
        \caption{DST}
    \end{subfigure}

    \begin{subfigure}{\linewidth}
        \centering
        \includegraphics[width=\linewidth]{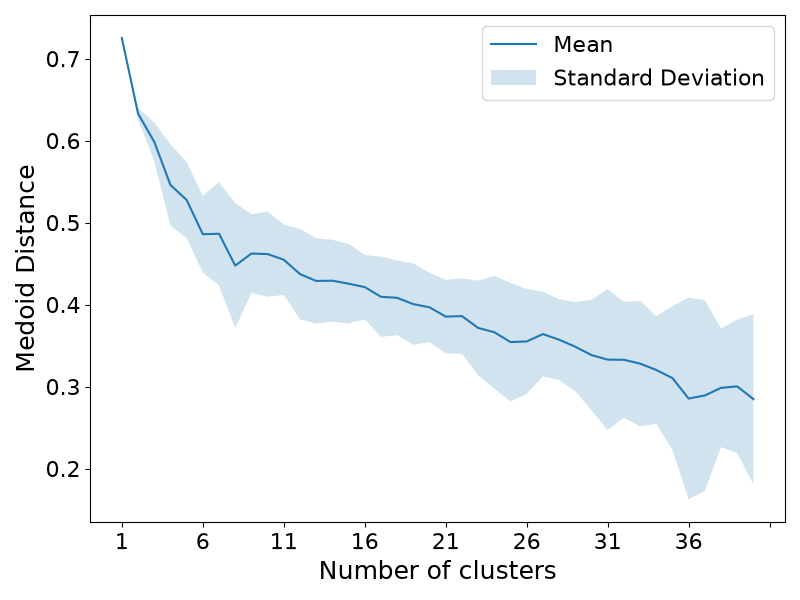}
        \caption{MineTrain}
    \end{subfigure}

    \caption{\label{fig:sensitivity}Sensitivity sweep on the cluster number parameter.}

\end{figure}

We performed a sensitivity analysis over the number of clusters $k$ by repeating the clustering procedure for values of $k$ ranging from 1 to 40 and measuring the resulting medoid distance. The results are shown in Figure~\ref{fig:sensitivity}. As expected, the average distance of trajectories to their respective medoid decreases as the number of clusters increases. However, the reduction in average distance is more pronounced for $k \leq 10$, after which the improvement slows visibly. At the same time, the deviation in medoid distance between clusters increases with larger values of $k$. This highlights a trade-off between creating smaller, more distinct groups and maintaining consistency within and across clusters: increasing the number of clusters can produce more compact groups, but also leads to greater variation in their medoid distance.

\end{document}